\documentclass[11pt]{article}

\usepackage[letterpaper,margin=1in]{geometry}
\usepackage[T1]{fontenc}
\usepackage[utf8]{inputenc}
\usepackage{newpxtext,newpxmath}
\usepackage{microtype}
\usepackage{graphicx}
\usepackage{booktabs}
\usepackage{amsmath}
\usepackage[table]{xcolor}
\usepackage[font=small,labelfont=bf]{caption}
\usepackage{enumitem}
\usepackage{titlesec}
\usepackage{titletoc}
\usepackage{float}
\usepackage{placeins}
\usepackage{xspace}
\usepackage{fontawesome5}
\usepackage{algorithm}
\usepackage[noEnd=true,indLines=true,endLComment=,italicComments=false]{algpseudocodex}
\usepackage[numbers,sort&compress]{natbib}
\usepackage[colorlinks,linkcolor=linkcol,citecolor=linkcol,urlcolor=linkcol]{hyperref}
\usepackage[most]{tcolorbox}
\usepackage{soul}

\definecolor{methodcolor}{HTML}{2C6FAD}
\definecolor{linkcol}{HTML}{3D4F73}
\colorlet{tablebest}{methodcolor!14}
\definecolor{idqlcolor}{HTML}{7FB2DF}
\definecolor{residualcolor}{HTML}{163E6B}
\newcommand{\tagidql}{{\scriptsize\textcolor{idqlcolor}{+ IDQL}}\xspace}
\newcommand{\tagresid}{{\scriptsize\textcolor{residualcolor}{+ residual RL}}\xspace}

\definecolor{sectioncolor}{HTML}{C94040}
\colorlet{hyptint}{sectioncolor!18}
\newcommand{\hyp}[1]{\texorpdfstring{{\setlength{\fboxsep}{1pt}\colorbox{hyptint}{\textbf{#1}}}}{#1}}
\newcommand{\qone}{\hyp{Q1}\xspace}
\newcommand{\qtwo}{\hyp{Q2}\xspace}
\newcommand{\sectionband}[1]{\strut#1}
\newcommand{\sectionnumbered}[1]{\sectionband{\thesection\hspace{0.8em}#1}}
\titleformat{\section}{\large\bfseries}{}{0pt}{\sectionnumbered}
\titleformat{name=\section,numberless}{\large\bfseries}{}{0pt}{\sectionband}
\renewenvironment{abstract}{\quotation\noindent{\centering\colorbox{sectioncolor!9}{\strut\bfseries Abstract}\par}\smallskip\lastline\noindent\ignorespaces}{\endquotation}
\titleformat{\subsection}{\normalsize\bfseries}{\thesubsection}{0.8em}{}
\titlespacing*{\section}{0pt}{1.6ex plus .4ex}{0.8ex}
\titlespacing*{\subsection}{0pt}{1.2ex plus .3ex}{0.5ex}
\setlist{nosep,leftmargin=1.4em}
\newcommand{\liveil}{\textcolor{methodcolor}{\textbf{live imitation}}\xspace}
\newcommand{\Liveil}{\textcolor{methodcolor}{\textbf{Live imitation}}\xspace}
\newcommand{\question}[1]{\paragraph{#1}}
\newcommand{\lastline}{\setlength{\parfillskip}{0pt plus .75\linewidth}\setlength{\emergencystretch}{1.5em}}
\AtBeginDocument{\lastline}
\DeclareCaptionFont{lastline}{\lastline}

\colorlet{takeawaytint}{sectioncolor!9}
\sethlcolor{takeawaytint}
\newcommand{\answer}[1]{\par\vspace{7pt}\noindent{\bfseries\hl{#1}}\par\vspace{8pt}}
\newtcolorbox{recipebox}[1]{enhanced,sharp corners,colback=white,colbacktitle=white,
  colframe=black,coltitle=black,boxrule=0pt,leftrule=0pt,rightrule=0pt,toprule=0.8pt,bottomrule=0.8pt,
  titlerule=0.4pt,titlerule style={black,line width=0.4pt},fonttitle=\normalfont,left=7pt,right=7pt,top=4pt,bottom=4pt,lefttitle=7pt,toptitle=2pt,
  bottomtitle=2pt,before skip=8pt,after skip=10pt,
  title={\refstepcounter{algorithm}\textbf{Algorithm~\thealgorithm}\enspace #1}}

\title{\vspace{-3.2em}\fontsize{22}{27}\selectfont \textcolor{methodcolor}{\textbf{Live Imitation:}} Robot Learning in Minutes\vspace{-0.3em}}
\author{\href{https://aneeshers.github.io}{Aneesh Muppidi}\thanks{Correspondence to \href{mailto:aneeshm@stanford.edu}{\texttt{aneeshm@stanford.edu}}.} \quad \href{https://ankile.com}{Lars Ankile} \quad \href{https://johnyao93.github.io}{John Hua Yao}\\\href{https://ajaysridhar.com}{Ajay Sridhar} \quad \href{https://jwbkim.github.io}{Ji Woong Kim} \quad \href{https://ai.stanford.edu/\string~cbfinn/}{Chelsea Finn}\\\raisebox{-.22em}{\includegraphics[height=1.15em]{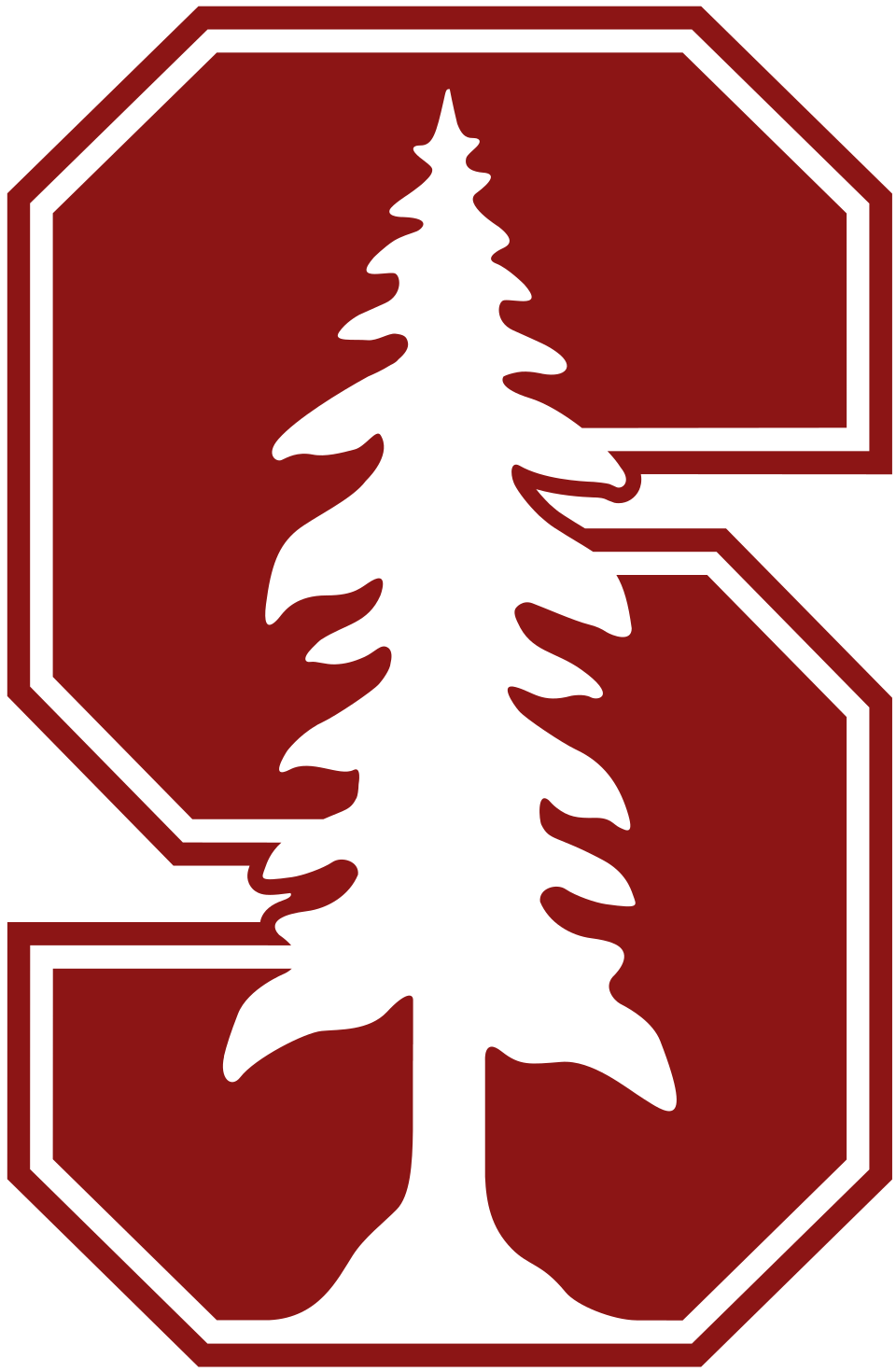}}\hspace{.35em}Stanford University}
\newcommand{\codeurl}{https://github.com/Aneeshers/live-imitation/tree/master}
\newcommand{\websiteurl}{https://aneeshers.github.io/live-imitation/}
\newcommand{\videourl}{https://aneeshers.github.io/live-imitation/video/}
\date{}

\begin{document}
\maketitle
\vspace{-2.7em}

\begin{figure}[H]
  \centering
  \captionsetup{font={small,lastline}}  \includegraphics[width=\linewidth]{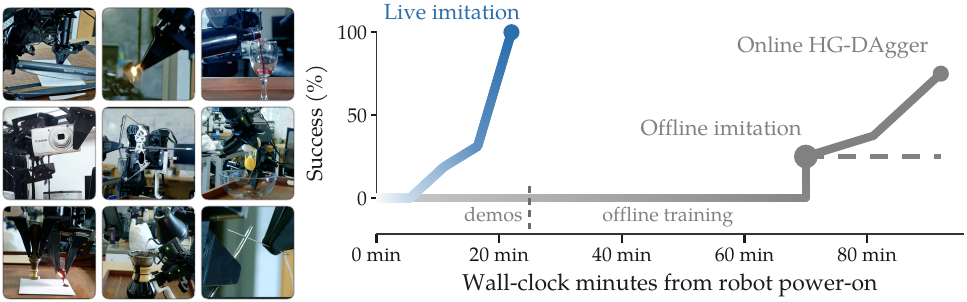}
  \caption{\Liveil learns bimanual manipulation tasks to high success in under an hour from robot power-on, while prior methods (offline imitation and online HG-DAgger) incur substantial wall-clock costs from demonstration collection and offline training. We evaluate on nine real-world bimanual tasks (left). On pouring wine (top right photo), where the robot picks up a glass and a bottle and pours without spilling, \liveil reaches 100\% success 22 minutes after power-on (right).}
  \label{fig:teaser}
\end{figure}

\begin{abstract}
Learning a reliable policy for a new manipulation task still takes hours or days of wall-clock time. Prior research has made significant progress optimizing for \emph{sample}-efficient rather than \emph{time}-efficient learning, often by collecting offline demonstrations and then using online human interventions and experience to improve the policy with imitation or reinforcement learning (RL). We find that a strikingly simple algorithm, which we call \liveil, can improve both the time and sample efficiency of learning over more complex prior approaches. Its core principle is to update the policy as quickly as possible: performing gradient steps concurrently with intervention collection and deploying the latest weights at every policy query, even mid-episode. We start this process from a randomly initialized policy, bypassing offline demonstration collection and pretraining. When precise human corrections are hard to provide, the data collected during \liveil can also seed residual RL, again without offline data. Across nine real-world bimanual tasks, \liveil, with optional RL, reaches 88 to 100\% success on seven tasks in 17 to 40 minutes from robot power-on, and 63 to 69\% on the two hardest tasks within an hour. On three of the four tasks where we compare against prior methods, it reaches high success before they even begin online learning. With the same online learning time, \liveil, with optional RL, outperforms prior human-in-the-loop imitation and RL methods by 12 to 25 percentage points with comparable or fewer online samples, even though these past methods use significant offline data and training.
\end{abstract}

\vspace{-1.1em}
\begin{center}
\href{\codeurl}{\faGithub~Code}\qquad
\href{\websiteurl}{\faGlobe~Project Page}\qquad
\href{\videourl}{\faYoutube~Video}
\end{center}

\clearpage
\section{Introduction}
\label{sec:intro}

\textit{How soon after turning on a robot can it learn to perform a new manipulation task reliably?}

Today, it still takes \textit{hours or even days} from robot power-on to a reliable policy for a new manipulation task. Cutting this wall-clock time to minutes would let robots learn new tasks on demand while reducing robot, GPU, and operator costs.

Because real-world robot data is expensive, prior work has instead optimized for sample efficiency, extracting as much learning as possible from each sample. This goal has produced algorithmic machinery such as offline pretraining~\citep{kelly2019hgdagger,liu2023sirius,pi2025pistar06,ankile2026mulligan}, offline data for value learning~\citep{nair2020awac,lee2021offline,ball2023rlpd,nakamoto2023calql,zhou2025wsrl}, many gradient updates per sample~\citep{chen2021redq,hiraoka2022droq,smith2023walk,doro2023replayratio}, ensembles of critics~\citep{chen2021redq,lee2021offline,ball2023rlpd,luo2024serl,luo2024hilserl}, and jointly optimized imitation and reinforcement learning (RL) objectives~\citep{chen2025conrft,dong2026expoft,xu2026rltoken}. Interactive imitation learning (IL) and RL methods also learn from human interventions~\citep{kelly2019hgdagger,hoque2021thriftydagger,jang2021bcz,liu2023sirius,luo2024hilserl,chen2025conrft,dong2026expoft}, typically as an addition to this machinery and its offline stages. Sample efficiency, however, ignores the time spent training on each sample, and counting only online samples hides the cost of the offline stages. Measured in wall-clock time, some of this machinery may cost more than it gains. Online human interventions, in contrast, correct the policy exactly where it currently fails. Still, in most prior methods they reach the policy only at the next retraining round~\citep{ross2011dagger,kelly2019hgdagger,liu2023sirius,ankile2026mulligan}, indirectly through a $Q$-function, or diluted by offline data in the replay buffer. We hypothesize that interactive learning should deliver each intervention to the policy directly and as quickly as possible, which raises two questions.

\qone \textit{Is obtaining a good initial policy through offline demonstration collection and training worth its wall-clock cost?} Intuitively, a better starting policy should need less online learning to reach high performance. We instead train a policy from random weights while the operator intervenes. Early episodes are almost entirely human-driven and become mostly autonomous as the policy improves. Surprisingly, the policy trained from random weights overtakes the offline-trained policy within minutes of online learning, saving an hour of demonstration collection and offline training (Section~\ref{sec:pretraining}). One likely reason is that offline demonstrations dilute the later interventions in each training batch.

\qtwo \textit{Does it matter how soon an intervention reaches the policy?} We train on interventions as they are collected and deploy updated weights throughout collection, so each intervention corrects a policy that has already learned from the previous ones. At matched sample counts, fully online interventions outperform batch-online interventions, which in turn outperform offline demonstrations, and fully online learning takes half the wall-clock time of batch-online learning (Section~\ref{sec:offline}).

Building on these findings, we introduce \liveil, which trains a policy from random weights while interventions are collected and deploys the latest weights at every policy query, even mid-episode. It has no offline stage, and its imitation core has no critic or reward model. While concurrent training is established in RL~\citep{mnih2016asynchronous,kalashnikov2018qtopt,luo2024serl}, we show that in interactive IL it lets us skip offline demonstration collection and pretraining. For tasks that require difficult, precise corrections, residual RL~\citep{johannink2019residual,ankile2025resip,ankile2025resfit} can be added on top, training on the policy and data \liveil has already accumulated, so it also requires no offline data (Section~\ref{sec:rl}).

Across nine real-world bimanual tasks, \liveil, with optional RL, achieves 88 to 100\% success on seven tasks in 17 to 40 minutes from robot power-on, and 63 to 69\% on the two hardest tasks within an hour (Section~\ref{sec:results}). On three of the four tasks where we compare against prior human-in-the-loop IL and RL methods, it reaches high success before they even begin online learning, and on all four it attains the best baseline's final success in 2.9 to 6.5 times less wall-clock time. At matched online learning time, \liveil, with optional RL, outperforms the best baseline by 12 to 25 percentage points, with comparable or fewer online samples (Table~\ref{tab:steps}). Making better use of online human interventions thus improves both time and sample efficiency while requiring substantially less algorithmic machinery than prior methods.

\section{How can we reduce wall-clock learning time?}
\label{sec:why}

\begin{figure}[!b]
  \centering
  \includegraphics[width=\linewidth]{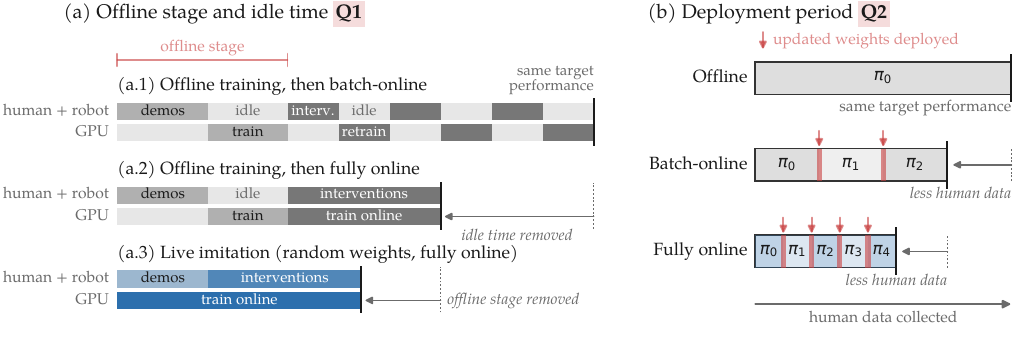}
  \caption{Two opportunities to reduce wall-clock learning time. (a) Eliminate idle time by training concurrently with data collection (a.2), and skip separate offline training (a.3). (b) Improve the sample efficiency of interactive learning by collecting interventions on a continually updated policy.}
  \label{fig:timeline}
\end{figure}

Interactive imitation learning pipelines typically begin with offline demonstration collection and training, followed by alternating rounds of intervention collection and policy training~\citep{ross2011dagger,kelly2019hgdagger,liu2023sirius,ankile2026mulligan} (Figure~\ref{fig:timeline}a.1). In these pipelines, training compute is idle during data collection, while the robot and operator wait during training. A natural way to reduce wall-clock time is to run intervention collection and policy training concurrently (Figure~\ref{fig:timeline}a.2). However, this still leaves a separate offline phase, and Section~\ref{sec:pretraining} asks whether it is worth its wall-clock cost (\qone, Figure~\ref{fig:timeline}a.3). Concurrent training also changes which policy each intervention corrects, which Section~\ref{sec:offline} studies (\qtwo, Figure~\ref{fig:timeline}b).

\subsection{\qone Is offline pretraining worth its wall-clock cost?}
\label{sec:pretraining}

The offline phase trains a policy on demonstrations, providing a good starting point for interactive learning. Intuitively, a pretrained policy lets the operator spend their time correcting mistakes rather than demonstrating the whole task, which a randomly initialized policy requires before interventions can help at all. A better starting point should also need less online learning to reach high success.

However, attaining this initial policy takes substantial wall-clock time. On cutting paper (Section~\ref{sec:tasks}), collecting 30 demonstrations takes 15 minutes, and training on them takes another 45. \textit{Does the online learning that pretraining saves outweigh the hour spent obtaining it?}

We test this by comparing standard training (offline imitation followed by online intervention training) to starting online intervention training directly from random weights. Each intervention episode is added to the replay buffer as soon as it ends, while the policy continuously trains on the data in the buffer. As the policy improves, episodes transition from being almost entirely human-driven to mostly autonomous with shorter human interventions.

\begin{figure}[!t]
  \centering
  \includegraphics[width=\linewidth]{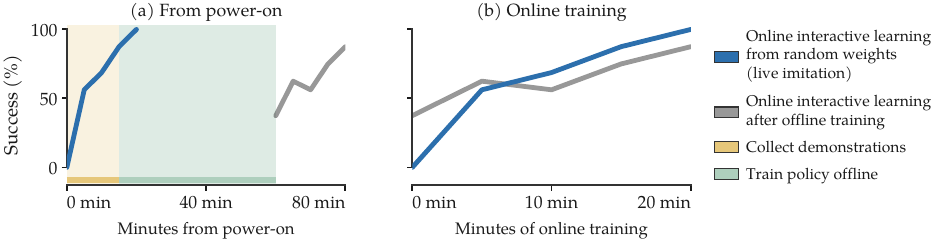}
  \caption{\textbf{The benefits of offline pretraining are short-lived on cutting paper.} A policy trained from random weights avoids the wall-clock cost of offline demonstration collection and training (a) and overtakes the pretrained policy within 10 minutes of online learning (b).}
  \label{fig:pretraining}
\end{figure}

From a wall-clock perspective, training from random weights reaches high success substantially sooner by eliminating the 60 minutes spent collecting demonstrations and training offline (Figure~\ref{fig:pretraining}a). The policy trained from random weights initially lags behind the offline-trained policy, but surprisingly overtakes it by minute 10 (Figure~\ref{fig:pretraining}b).

We hypothesize that two factors contribute to this result. First, collecting offline demonstrations can be a less efficient use of human time than collecting interventions in states visited by the learning policy. Second, offline demonstrations can dilute the replay buffer, causing new interventions to be sampled less frequently (Appendix~\ref{app:dilution}). \answer{The benefits of offline pretraining may not justify its wall-clock cost.}

\FloatBarrier

\subsection{\qtwo Does it matter how soon an intervention reaches the policy?}

\label{sec:offline}
\label{sec:speed}

In interactive imitation learning, interventions are typically collected in batches under a fixed policy, with updated policies deployed between batches~\citep{ross2011dagger,kelly2019hgdagger,mandlekar2020human,hoque2021lazydagger,hoque2021thriftydagger,liu2023sirius,wu2025robocopilot,ankile2026mulligan}. As a result, the operator may repeatedly correct mistakes that the policy could have already learned to avoid. Deploying updated weights throughout data collection allows subsequent interventions to correct a policy that has already learned from previous corrections (Figure~\ref{fig:timeline}b). \textit{Is an intervention collected this way worth more than one collected in a batch?}

We compare imitation learning from random weights using three ways of data collection: offline, batch-online, and fully online. Batch-online learning alternates 4 minutes of collection under a fixed policy with 4 minutes of retraining, whereas fully online learning trains and deploys updated weights throughout collection. We match offline demonstrations to fully online learning in either the number of human actions or the total number of actions (human and autonomous). Batch-online and fully online learning are compared at matched total sample counts. We evaluate on two bimanual tasks: cutting paper (Section~\ref{sec:pretraining}) and pouring wine (Section~\ref{sec:tasks}), where the robot picks up a glass and a bottle and pours without spilling.

\begin{figure}[!htbp]
  \centering
  \includegraphics[width=\linewidth]{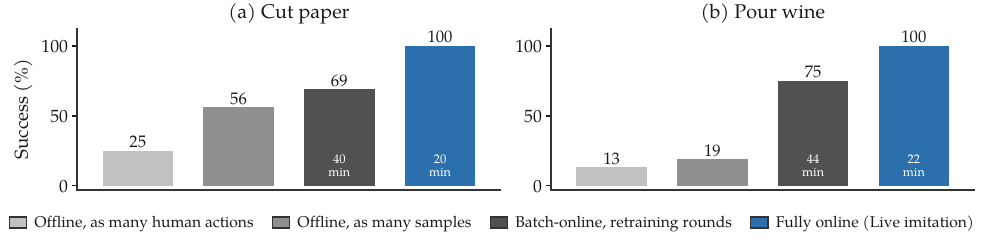}
  \caption{\textbf{Fully online imitation achieves higher success at matched sample counts and in half the wall-clock time of batch-online learning.} Offline demonstrations are matched to fully online learning in either human actions or total actions, while batch-online learning is matched in total actions. Numbers inside the bars indicate wall-clock learning time.}
  \label{fig:why}
\end{figure}

On both cutting paper and pouring wine, online learning outperforms offline imitation, and fully online learning outperforms batch-online learning at matched sample counts (Figure~\ref{fig:why}). Fully online learning reaches 100\% success on both tasks, compared to 69\% and 75\% for batch-online learning, while taking half the wall-clock time (Appendix~\ref{app:imitationspeed}).

\answer{Interventions that reach the policy sooner improve sample efficiency and reduce wall-clock learning time.}

\section{\texorpdfstring{\Liveil}{Live imitation}}
\label{sec:recipe}

The findings in Section~\ref{sec:why} suggest a simple algorithm for time and sample-efficient robot learning, which we call \liveil (Algorithm~\ref{alg:liveil}). From robot power-on, two processes run concurrently. The robot and operator collect episodes and intervene on the latest policy, and a learner trains that policy from random weights on all data collected so far. Appendix~\ref{app:method} gives implementation details and hyperparameters.

At each control step $t$, the robot receives an observation $o_t$ (camera images and joint positions) and executes an action $a_t$ (joint-position targets). The policy $\pi_\theta(A_t\mid o_t)$, with parameters $\theta$, predicts a chunk $A_t$ of $H$ future actions, of which the robot executes the first $E$ before querying it again~\citep{zhao2023aloha,chi2023diffusion}. Each such request is a policy query, which occurs every $E$ control steps when the robot needs a new chunk. A binary label $h_t$ records whether the operator ($h_t=1$) or the policy ($h_t=0$) controls step $t$. An episode $\tau=\big((o_t,a_t,h_t)\big)_{t=0}^{T}$, with final step $T$, ends with a binary success label $y$ from the operator, and all episodes are stored in a replay buffer $\mathcal{D}$ that is empty at power-on.

The robot and operator loop over episodes. At every step of an episode, the operator decides whether to intervene, which sets $h_t$, and $a_t$ is the operator's action if $h_t=1$ and the policy's otherwise. At every policy query, the robot requests a chunk from the learner, which samples it with the most recent weights. The deployed policy is thus refreshed at every policy query, even mid-episode, rather than once per round. When the episode ends, the operator labels $y$, and the episode is added to the buffer, $\mathcal{D}\gets\mathcal{D}\cup\{(\tau,y)\}$.

Concurrently, the learner trains $\pi_\theta$ by imitating the operator's actions in successful episodes,
\begin{equation}
\mathcal{L}_{\text{IL}}(\theta)=-\,\mathbb{E}_{(\tau,y)\sim\mathcal{D},\;t:\,h_t=1,\,y=1}\big[\log\pi_\theta(A^{h}_t\mid o_t)\big],
\label{eq:bc}
\end{equation}
where $A^{h}_t$ is the chunk of actions the operator took from step $t$. Failed episodes and the policy's own actions are not imitated, but all episodes are retained in $\mathcal{D}$ for optional RL. We use a diffusion policy and optimize the standard denoising surrogate of Equation~\eqref{eq:bc}~\citep{ho2020ddpm,chi2023diffusion} (Appendix~\ref{app:bc}). The learner repeatedly takes a gradient step on a minibatch from $\mathcal{D}$ and publishes the new weights, without rounds and without training to convergence.

Updating the policy as quickly as possible means minimizing policy lag, the age of the deployed weights when the operator takes over (Section~\ref{sec:speed}). Asynchronous actor-learner systems on real robots typically serve inference on separate hardware or tolerate weights that are seconds to minutes old~\citep{kalashnikov2018qtopt,luo2024serl,luo2024hilserl}. In contrast, our custom CUDA kernels for training and inference let the same two GPUs train the imitation policy about $3\times$ faster than stock JAX~\citep{bradbury2018jax} while serving each policy query in a median of 11.8\,ms, for a median policy lag of 115\,ms (Appendix~\ref{app:engineering}).

The learner loop is also compatible with sparse-reward off-policy RL. The buffer $\mathcal{D}$ contains every policy and operator step since power-on, and the operator's success labels define a sparse reward, $r_{t+1}=1$ if the episode succeeds at step $t+1$ and $r_{t+1}=0$ otherwise, so no wall-clock time is spent training a reward classifier. As in other human-in-the-loop RL methods, interventions are added to the same buffer as the policy's rollouts~\citep{luo2024hilserl,dong2026expoft}, but \liveil keeps no separate buffer of offline demonstrations and no offline-to-online sampling ratio~\citep{ball2023rlpd}. An RL update adds an ensemble of $M$ critics $Q_{\psi_1},\dots,Q_{\psi_M}$ with parameters $\psi_1,\dots,\psi_M$, following REDQ~\citep{chen2021redq}, and a policy-improvement step that forms the deployed policy $\hat\pi$ from $\pi_\theta$ and the critics (Algorithm~\ref{alg:liveil}, RL block). The operator continues to intervene during RL. A transition spans $n$ control steps, and $A^{(n)}_t=(a_t,\dots,a_{t+n-1})$ denotes the actions executed over them by the policy or the operator, so $A^{(1)}_t=a_t$. Each critic $Q_{\psi_i}$, $i=1,\dots,M$, minimizes the standard $n$-step temporal-difference loss $\mathcal{L}_Q$ on transitions sampled uniformly from $\mathcal{D}$, whose target bootstraps from the minimum over a random pair $\mathcal{I}$ of target critics $Q_{\bar\psi_j}$, with parameters $\bar\psi_j$, at the next $n$ actions of the deployed policy $\hat\pi$~\citep{chen2021redq} (Equation~\eqref{eq:td}, Appendix~\ref{app:rl}). Success is the only terminal state. A failed episode is ended by the operator rather than by the task, so it is treated as truncated, and its last transition still bootstraps. Because the target actions are drawn from $\hat\pi$ rather than read from $\mathcal{D}$, the critics estimate the value of the deployed policy from data collected by earlier policies and by the operator. We consider two policy-improvement steps, \textsc{Residual} and \textsc{Selection}, detailed in Algorithm~\ref{alg:rl} (Appendix~\ref{app:rl}).

In \textsc{Residual}, residual RL~\citep{silver2018residual,johannink2019residual,ankile2025resip,ankile2025resfit}, the operator freezes the policy, $\bar\pi\gets\pi_\theta$, once success stops improving, and imitation stops. A residual actor $\mu_\phi$ with parameters $\phi$ then corrects the frozen policy's action $b_t$ at every step. The robot executes $\hat a_t=b_t+\sigma\odot\mu_\phi(o_t,b_t)$, where $\odot$ is the elementwise product and $\sigma$ bounds the correction to each joint (Equation~\eqref{eq:residual}, Appendix~\ref{app:resid}). The last layer of $\mu_\phi$ is initialized at zero, so the robot initially executes $\bar\pi$ exactly. Every step in $\mathcal{D}$, including those collected before the freeze, is assigned a base action $b_t$ (Appendix~\ref{app:resid}). The critics are defined over single control steps ($n=1$), with the target action of $\mathcal{L}_Q$ given by the corrected action at $(o_{t+1},b_{t+1})$, and the actor maximizes the ensemble's mean value of its corrected actions~\citep{chen2021redq,fujimoto2018td3},
\begin{equation}
\mathcal{L}_{\mu}(\phi)=-\,\mathbb{E}_{(o_t,b_t)\sim\mathcal{D}}\Big[\frac{1}{M}\sum_{i=1}^{M}Q_{\psi_i}\big(o_t,\,b_t+\sigma\odot\mu_\phi(o_t,b_t)\big)\Big].
\label{eq:actor}
\end{equation}
Appendix~\ref{app:resid} gives the architecture, target-policy smoothing, and a penalty on saturated actor outputs. After the freeze, the GPU that trained $\pi_\theta$ trains the critics and the actor instead (Appendix~\ref{app:engineering}).

In \textsc{Selection}, imitation continues, and at every policy query the deployed policy samples $K$ chunks from $\pi_\theta$ and executes the best one, the chunk whose $E$ executed actions receive the highest value from the critics, as in IDQL~\citep{hansenestruch2023idql} (Equation~\eqref{eq:select}, Appendix~\ref{app:rl}). The critics score the $E$ executed actions rather than the full predicted chunk, so $n=E$, and the target actions of $\mathcal{L}_Q$ are selected the same way. Unlike \textsc{Residual}, \textsc{Selection} can only execute actions that $\pi_\theta$ produces.

Both RL updates train only on the buffer $\mathcal{D}$ collected since power-on, so adding RL to \liveil requires no offline data collection and no offline training.

\vspace{3pt}
\begin{figure}[H]
\begin{recipebox}{{\setlength{\fboxsep}{1.5pt}\colorbox{tablebest}{\Liveil}}, with optional RL\label{alg:liveil}}
\begin{algorithmic}
\normalsize
\LComment{\color{methodcolor} Robot and operator}
\State Initialize $\pi_\theta$ with random weights and an empty buffer $\mathcal{D}$
\For{each episode}
  \For{each step $t$ until the episode ends}
    \State Operator sets $h_t$; $a_t\gets$ operator's action if $h_t=1$, else from $\pi_\theta$ (or $\hat\pi$ with RL)
    \State Execute $a_t$ and append $(o_t,a_t,h_t)$ to $\tau$
  \EndFor
  \State Operator labels success $y$; $\mathcal{D}\gets\mathcal{D}\cup\{(\tau,y)\}$
\EndFor
\vspace{3pt}
\LComment{\color{methodcolor} Learner (concurrently)}
\Loop
  \State Train $\pi_\theta$ by minimizing $\mathcal{L}_{\text{IL}}$ (Eq.~\ref{eq:bc}) on a minibatch from $\mathcal{D}$, and publish $\theta$
\EndLoop
\vspace{3pt}
\LComment{\color{methodcolor} Optional RL, one of}
\State \textsc{Residual}: freeze $\bar\pi\gets\pi_\theta$, set $\hat\pi$ to $b_t+\sigma\odot\mu_\phi(o_t,b_t)$, and train on $\mathcal{L}_Q$ ($n=1$) and $\mathcal{L}_\mu$
\State \textsc{Selection}: alongside imitation, set $\hat\pi$ to the best of $K$ chunks, and train on $\mathcal{L}_Q$ ($n=E$)
\end{algorithmic}
\end{recipebox}
\end{figure}

\FloatBarrier

\section{Experiments}
\label{sec:results}

Our experiments ask three questions:
\begin{enumerate}[label=\textbf{\arabic*)},leftmargin=2em]
    \item How does \liveil compare to prior online human-in-the-loop imitation and RL methods in time and sample efficiency (Section~\ref{sec:comparison})?
    \item Can collecting more offline demonstrations close the performance gap with \liveil (Section~\ref{sec:morebc})?
    \item Can \liveil be combined with RL to improve the policy without additional offline data collection or training (Section~\ref{sec:rl})?
\end{enumerate}

\subsection{Tasks}
\label{sec:tasks}

\begin{figure}[!tb]
  \centering
  \includegraphics[width=\linewidth]{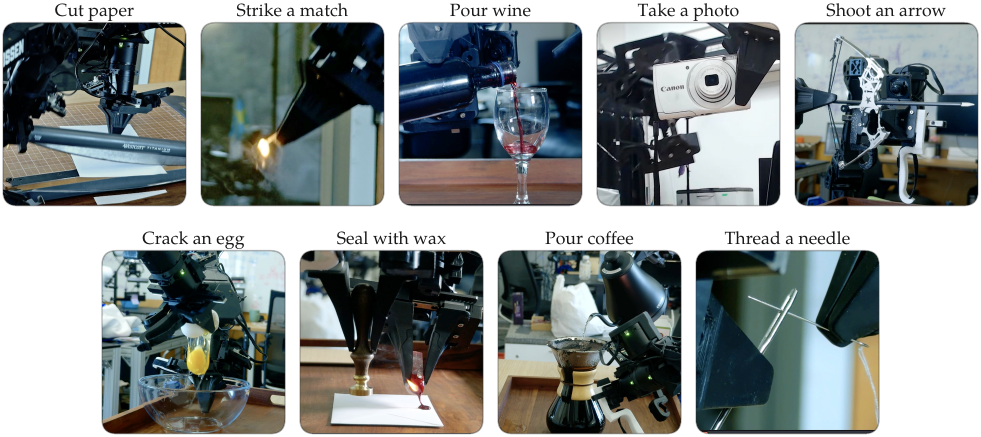}
  \caption{\textbf{The nine real-world bimanual tasks.}}
  \label{fig:tasks}
\end{figure}

Figure~\ref{fig:tasks} shows the nine real-world bimanual tasks. In \textit{cutting paper}, the robot slides a sheet of paper under a paper slicer and cuts it. In \textit{striking a match}, it picks up a matchbox and strikes a match against it until the match lights. In \textit{pouring wine}, it picks up a glass and a bottle and pours wine without spilling. In \textit{taking a photo}, our longest-horizon task, it turns on a camera, picks it up, takes a picture, and puts the camera back. In \textit{shooting an arrow}, it picks up a bow, draws the arrow back, and releases it. In \textit{cracking an egg}, it cracks an egg against the edge of a bowl, deposits the contents in the bowl, and places the shell in a second bowl. In \textit{sealing with wax}, it drips wax onto the flap of an envelope, sets the candle aside, and presses a stamp into the wax to seal the envelope. In \textit{pouring coffee}, it pours water from a kettle into a pour-over dripper containing ground coffee and returns the kettle to the table. Finally, in \textit{threading a needle}, it passes a small needle through the eye of a bigger needle.

Many of these tasks involve physical processes beyond rigid-object motion, such as liquid flow, wax melting and solidification, frictional ignition, material fracture, and the release of elastic energy. Several tasks also consume materials or change them irreversibly, requiring the operator to replenish eggs, matches, or paper between trials. Rapid learning is particularly valuable in this setting, where each trial may require resetting the scene and replacing consumables.

\subsection{Baselines}
\label{sec:baselines}

We evaluate \liveil with imitation alone and with the two optional RL updates described in Section~\ref{sec:recipe}, \liveil \textcolor{idqlcolor}{+ IDQL} (\textsc{Selection}) and \liveil \textcolor{residualcolor}{+ residual RL} (\textsc{Residual}). We compare against prior online human-in-the-loop imitation and RL methods, as well as offline imitation (Table~\ref{tab:pipelines}).

HG-DAgger~\citep{kelly2019hgdagger} trains an initial policy on offline demonstrations and then learns from human interventions. To give HG-DAgger the same benefits of concurrent data collection and training, we replace its alternating collection and training rounds with the online imitation procedure of \liveil. We refer to this baseline as Online HG-DAgger. EXPO-FT~\citep{dong2026expoft} is a modern human-in-the-loop RL method that jointly trains an imitation policy and an edit policy using a learned critic. It initializes its imitation policy from offline demonstrations, trains a reward classifier, and retains a separate offline replay buffer for subsequent RL updates. HIL-SERL~\citep{luo2024hilserl} uses human interventions and offline demonstrations to train a policy with SERL~\citep{luo2024serl}. It also trains a reward classifier before online learning. For offline imitation, we train a policy on a fixed dataset of human demonstrations, with no subsequent interactive learning. We vary the number of demonstration samples and train each policy offline until its evaluated success stops improving.

For comparisons with online human-in-the-loop methods, we use the same online learning time budget and evaluation protocol for each method on a given task. All methods run on the same robot and the same two GPUs, and we optimized each baseline's learner for throughput. For comparisons with offline imitation, we instead control the number of collected samples, as described below. Every success rate is over 16 evaluation trials.

\begin{table}[!htbp]
\centering\small
\caption{\textbf{\Liveil has no offline stages.} Prior online human-in-the-loop methods first collect demonstrations and train a policy, a reward classifier, or both.}
\label{tab:pipelines}
\setlength{\tabcolsep}{3pt}
\fontsize{10pt}{12pt}\selectfont
\begin{tabular*}{\linewidth}{@{\extracolsep{\fill}}lll@{}}
\toprule
Method & Offline stages & Online stages \\
\midrule
\Liveil & None & Imitation \\
\Liveil + IDQL & None & Imitation, RL action selection \\
\Liveil + residual RL & None & Imitation, then residual RL \\
Online HG-DAgger & Collect demos; train policy & Imitation \\
EXPO-FT & Collect demos; train policy, reward classifier & Joint imitation and RL \\
HIL-SERL & Collect demos; train reward classifier & RL \\
Offline imitation & Collect demos; train policy & None \\
\bottomrule
\end{tabular*}
\end{table}

\subsection{How efficient is \liveil?}
\label{sec:comparison}

\begin{figure}[!htbp]
  \centering
  \includegraphics[width=\linewidth]{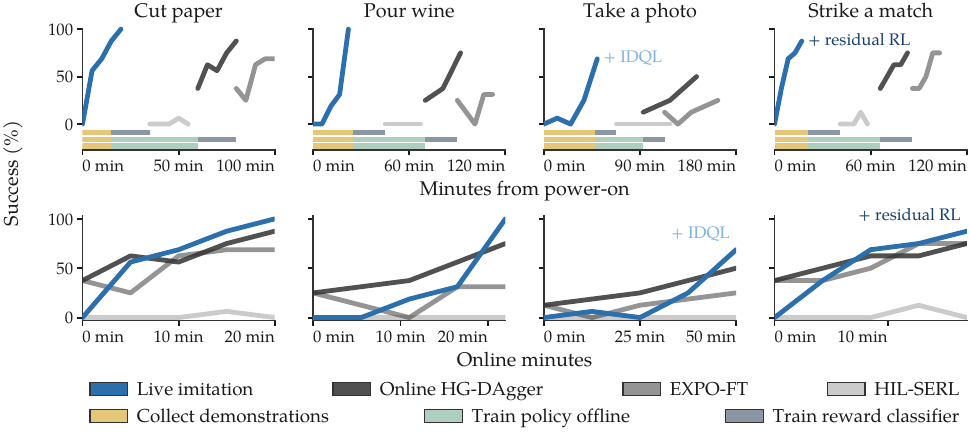}
  \caption{\textbf{\Liveil reaches high success before the baselines begin online learning (top), and outperforms them at matched online learning time (bottom).} We show the best variant of \liveil on each task, with \tagidql on taking a photo and \tagresid  on striking a match, with every variant in Appendix~\ref{app:results}.}
  \label{fig:results}
\end{figure}

If the answers to \qone and \qtwo carry over to complete methods, \liveil should match or exceed prior human-in-the-loop methods at matched online learning time while skipping their offline stages. We first compare \liveil with Online HG-DAgger, EXPO-FT, and HIL-SERL on cutting paper, pouring wine, taking a photo, and striking a match. Each baseline collects 30 demonstrations before online learning. Collecting these demonstrations takes 15--48 minutes across tasks, followed by 45 minutes of offline policy training for Online HG-DAgger and EXPO-FT. EXPO-FT and HIL-SERL also require 20 minutes of reward classifier training before online learning. We compare success as a function of wall-clock time from power-on, online learning time (Figure~\ref{fig:results}), and online samples (Table~\ref{tab:steps}).

\begin{table}[!htbp]
\centering\small
\caption{\textbf{\Liveil matches or exceeds the sample efficiency of the baselines.} Online steps, including steps under operator control, at the first evaluation at or above each success level, so each entry is an upper bound. \Liveil is its best variant on each task, as in Figure~\ref{fig:results}, marked where it adds IDQL or residual RL. The 30 offline demonstrations each baseline collected first are not counted.}
\label{tab:steps}
\setlength{\tabcolsep}{4pt}
\begin{tabular}{@{}lrrrrrrrrr@{}}
\toprule
& \multicolumn{3}{c}{Cut paper} & \multicolumn{3}{c}{Pour wine} & \multicolumn{1}{c}{Take a photo} & \multicolumn{2}{c}{Strike a match} \\
\cmidrule(lr){2-4}\cmidrule(lr){5-7}\cmidrule(lr){8-8}\cmidrule(lr){9-10}
Online steps to reach & 50\% & 75\% & 100\% & 50\% & 75\% & 100\% & 50\% & 50\% & 75\% \\
\midrule
\Liveil & \cellcolor{tablebest}0.8k & \cellcolor{tablebest}2.8k & \cellcolor{tablebest}3.7k & 8.0k & \cellcolor{tablebest}8.0k & \cellcolor{tablebest}8.0k & \cellcolor{tablebest}10.7k \tagidql{} & 1.9k & \cellcolor{tablebest}3.1k \tagresid{} \\
Online HG-DAgger & 1.0k & 3.1k & -- & \cellcolor{tablebest}7.3k & 9.5k & -- & 13.4k & \cellcolor{tablebest}1.3k & 4.9k \\
EXPO-FT & 1.9k & -- & -- & -- & -- & -- & -- & 2.4k & 3.5k \\
HIL-SERL & -- & -- & -- & -- & -- & -- & -- & -- & -- \\
\bottomrule
\end{tabular}
\end{table}

\Liveil learns both cutting paper and pouring wine to 100\% success in 20 and 22 minutes, respectively, before any baseline begins online learning. On striking a match, \liveil with residual RL reaches 88\% success in 17 minutes, before the earliest baseline begins online learning at minute 41. On taking a photo, \liveil reaches 63\% success in 50 minutes, or 69\% with IDQL. On three of the four tasks, \liveil thus reaches high success before any baseline begins online learning. Measured to the best baseline's final success, \liveil is 2.9 times faster in wall-clock time on taking a photo and up to 6.5 times faster on striking a match with residual RL.

Even when we exclude the offline stages, the best variant of \liveil outperforms the best online baseline on all four tasks, by 12 to 25 percentage points at the end of the same online learning budget (Figure~\ref{fig:results}, bottom; Table~\ref{tab:results}). Consistent with \qone, Online HG-DAgger initially benefits from its pretrained policy on cutting paper and pouring wine, but \liveil overtakes it during online learning. Its success at the start of online learning is that of offline imitation on its 30 demonstrations, so Figure~\ref{fig:results} (bottom) also compares \liveil with offline imitation on these tasks. EXPO-FT also starts from a pretrained policy, but its success initially drops on both tasks when online learning begins. HIL-SERL learns little within our online learning budgets, never exceeding 13\% success. \Liveil eliminates offline preparation and uses its online learning time more effectively.

The same holds when online learning is measured in samples rather than minutes. Table~\ref{tab:steps} counts the online steps, including those under operator control, each method took to first reach 50, 75, and 100\% success, excluding the baselines' 30 demonstrations. \Liveil reaches each level with no more online steps than any baseline on seven of the nine task and level pairs, and it alone reaches 100\% on cutting paper and pouring wine. The two exceptions are the 50\% level on pouring wine and striking a match, which Online HG-DAgger crosses first from its pretrained start, consistent with \qone.

\subsection{Can more offline demonstrations close the gap?}
\label{sec:morebc}

Section~\ref{sec:why} suggests that a correction in a state the learning policy visits is worth more than a demonstration, so more demonstrations should not substitute for online corrections. To test whether collecting more offline demonstrations can achieve similar success, we compare against offline imitation on four additional tasks, shooting an arrow, cracking an egg, sealing with wax, and pouring coffee. For each task, we run \liveil for 40 minutes and train offline imitation policies on datasets containing the same number of steps as the entire \liveil replay buffer, 1.5 times as many, and twice as many. The matched count includes both autonomous and human-controlled steps from \liveil, whereas all steps in the offline dataset are demonstrations. Each offline policy trains until its evaluated success stops improving.

\begin{figure}[!htbp]
  \centering
  \includegraphics[width=\linewidth]{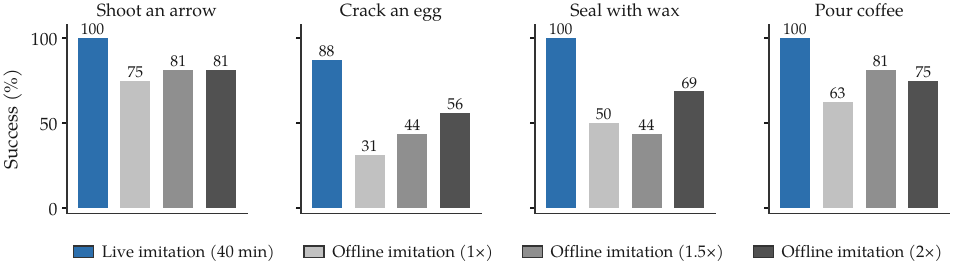}
  \caption{\textbf{Doubling the number of offline samples does not close the gap with \liveil.} Offline imitation is trained until success stops improving, using 1, 1.5, or 2 times as many samples as \liveil collects in 40 minutes.}
  \label{fig:moretasks}
\end{figure}

\Liveil reaches 88--100\% success across the four tasks (Figure~\ref{fig:moretasks}). With twice the number of samples, offline imitation reaches only 56--81\% success. Although collecting more demonstrations helps on some tasks, particularly cracking an egg, it does not consistently improve performance. Together with Section~\ref{sec:offline} and Table~\ref{tab:steps}, these results suggest that collecting human supervision in states visited by the learning policy is more sample efficient than simply collecting additional demonstrations, and no less sample efficient than prior online methods that start from them.

\subsection{Can \liveil be combined with RL?}
\label{sec:rl}
\label{sec:improvement}

So far, we have shown that imitation learning alone can solve a range of tasks in minutes. However, some tasks require corrections that are difficult for a human operator to provide reliably. \textit{Can RL improve the policy on such tasks while retaining the wall-clock benefits of \liveil?}

\begin{figure}[!t]
  \centering
  \includegraphics[width=\linewidth]{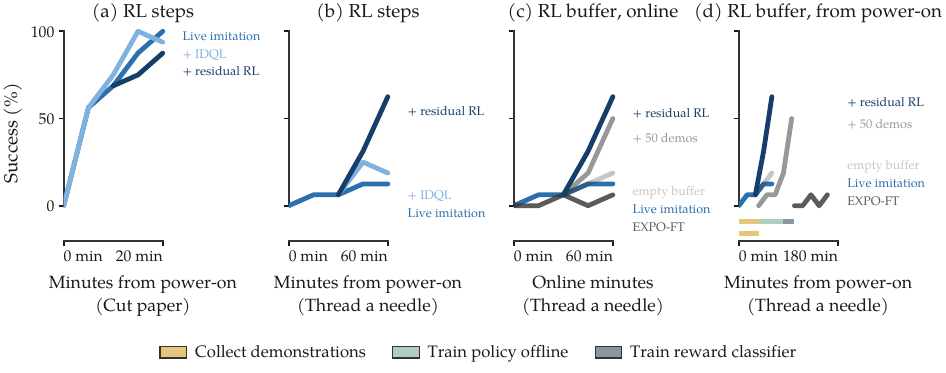}
  \caption{\textbf{Residual RL improves performance when precise human corrections are difficult to provide, and benefits from reusing the data collected during \liveil.} (a,~b)~\Liveil alone and with each RL variant on cutting paper and threading a needle. On threading a needle, both RL variants start from the imitation policy at minute 30. (c,~d)~Residual RL on threading a needle, starting with the data collected during \liveil, an empty buffer, or 50 additional offline demonstrations, compared with EXPO-FT, against online learning time~(c) and time from robot power-on~(d). Bars in (d) mark the offline stages.}
  \label{fig:improvement}
  \label{fig:residualbuffer}
\end{figure}
We compare \liveil with its two RL variants on cutting paper and threading a needle (Figure~\ref{fig:improvement}a,b). These tasks differ in the types of corrections the operator needs to provide. On cutting paper, the operator can readily correct the robot's movements of the paper and lever. On threading a needle, the operator must provide much finer corrections to align the small needle with the eye of the larger needle. On cutting paper, \liveil alone reaches 100\% success, and neither IDQL nor residual RL improves final performance.

On threading a needle, we switch from imitation to residual RL after 30 minutes, when the policy achieves approximately 6\% success. Starting from this checkpoint, residual RL raises success to 63\% over the next 30 minutes, whereas continuing imitation reaches only 13\%. IDQL, introduced at the same checkpoint, reaches 19\%. One possible explanation is that residual RL can refine the actions produced by the imitation policy, whereas IDQL must choose among its existing action samples. Neither RL variant requires offline data collection or training. In contrast, EXPO-FT reaches only 6\% success after the same online learning time, despite collecting 30 demonstrations, pretraining its policy, and training a reward classifier (Figure~\ref{fig:residualbuffer}c,d). These results suggest that residual RL can complement human interventions when the operator struggles to provide precise corrective actions.

\phantomsection\label{sec:buffer}
\textit{What data does RL need?} \qone applies to the offline stages of RL as well. Prior real-world RL methods often rely on offline demonstrations to accelerate learning, maintaining separate offline and online buffers and sampling from them at a prescribed ratio~\citep{ball2023rlpd,luo2024hilserl,dong2026expoft}. By the time we switch to RL, however, \liveil has already collected human demonstrations, interventions, and autonomous rollouts. We investigate whether this data can replace the need for a separate offline dataset.

On threading a needle, we initialize residual RL from the same imitation policy checkpoint at minute 30 and compare three replay buffer configurations. The first starts with an empty buffer, the second retains all data collected during \liveil, and the third supplements this data with 50 offline demonstrations in a separate buffer, sampled at a 1:1 offline-to-online ratio. All configurations continue to collect experience during RL. With the data collected during \liveil, residual RL reaches 63\% success after 30 minutes of RL. Starting RL with an empty buffer reaches only 19\% success in the same time (Figure~\ref{fig:residualbuffer}c,d). The experience collected during imitation is useful for training the initial policy and also for subsequent value learning. Adding 50 offline demonstrations does not improve performance. Residual RL reaches 50\% success with the additional demonstrations, compared with 63\% without them, despite the additional wall-clock time needed to collect the demonstrations. 

We also compare stopping imitation at the switch to residual RL with continuing imitation and RL concurrently, since stopping imitation frees compute for more RL updates per sample, a key factor in sample-efficient RL~\citep{chen2021redq,hiraoka2022droq,ball2023rlpd,doro2023replayratio}. Stopping imitation reaches 63\% success, compared with 19\% when imitation continues, within the same wall-clock budget (Appendix~\ref{app:fork}). 

These experiments show that \liveil can provide both a base policy and useful experience for residual RL without requiring a separate offline learning stage or tuning an offline-to-online sampling ratio.

\section{Related work}
\label{sec:related}

\noindent\textbf{Interactive imitation learning.} Behavior cloning has been widely used to learn robot manipulation policies from offline demonstrations~\citep{zhao2023aloha,chi2023diffusion,mandlekar2021robomimic,zhao2024alohaunleashed,ankile2024juicer}, but errors during execution can lead the policy to states not covered by the demonstrations. Interactive imitation learning addresses this distribution shift by obtaining expert supervision in states visited by the learning policy~\citep{ross2011dagger}. Prior work has studied when to solicit human interventions~\citep{kelly2019hgdagger,hoque2021thriftydagger} and how to effectively collect and learn from corrective demonstrations~\citep{laskey2017comparing,spencer2020interventions,mandlekar2020human,liu2023sirius,torne2024casher,ankile2026mulligan}. A common practice in interactive imitation learning for robotic manipulation is to first train a policy on offline demonstrations, providing an initial policy for the human to correct~\citep{kelly2019hgdagger,mandlekar2020human,liu2023sirius,ankile2026mulligan}. We challenge the need for this offline stage, demonstrating that interactive imitation learning from random weights can improve both sample and wall-clock efficiency (Section~\ref{sec:pretraining}).

\noindent\textbf{Human-in-the-loop reinforcement learning.} Human interventions have also been used to accelerate reinforcement learning by guiding exploration~\citep{luo2024hilserl,chen2025conrft,dong2026expoft}, while reward-based policy improvement can enable the policy to improve beyond the quality of human corrective actions~\citep{luo2024hilserl,zhao2025silri}. Prior work has combined human interventions with RL through both continuous online learning~\citep{luo2024hilserl,chen2025conrft,dong2026expoft} and successive rounds of experience collection and policy improvement~\citep{pi2025pistar06}. These approaches often leverage offline demonstrations to initialize the policy or accelerate value learning~\citep{luo2024hilserl,chen2025conrft,dong2026expoft}, as do methods that fine-tune pretrained imitation policies with RL~\citep{haldar2023fish,ren2025dppo,yuan2025policydecorator,ankile2025resip,ankile2025resfit}. In contrast, we find that fully online imitation can provide both the initial policy and the experience needed for subsequent residual RL~\citep{silver2018residual,johannink2019residual,ankile2025resip,ankile2025resfit}, eliminating the wall-clock cost of separate offline data collection and the need for a separate offline replay buffer in our experiments (Section~\ref{sec:buffer}).

\noindent\textbf{Asynchronous learning of robot behavior.} Performing gradient updates concurrently with data collection is an established means of accelerating reinforcement learning, both in simulation~\citep{mnih2016asynchronous} and on physical robots~\citep{gu2017deep,kalashnikov2018qtopt,kalashnikov2022mtopt,luo2024serl}. Asynchronous learning has also been applied to imitation learning with automated experts in simulation~\citep{monfort2017asynchronous} and to interactive post-training of pretrained robot policies~\citep{pan2026sop}. In contrast, we demonstrate that real-world bimanual manipulation policies can be learned from random weights entirely through asynchronous interactive imitation learning, without a separate offline data collection or training stage. Moreover, beyond the wall-clock savings of concurrent data collection and training, we show that deploying updated policies throughout intervention collection, rather than collecting interventions in batches under a fixed policy, improves the sample efficiency of interactive imitation learning (Section~\ref{sec:offline}).

\section{Conclusion}

We study how to reduce the wall-clock time required to learn reliable robot policies. We find that offline demonstration collection and training can incur substantial wall-clock costs with short-lived benefits, and that collecting human interventions while continually updating the deployed policy improves the sample efficiency of interactive learning. Together, these findings enable \liveil, which improves the time efficiency of robot learning and matches or exceeds the sample efficiency of prior online human-in-the-loop imitation and RL methods. Across nine real-world bimanual manipulation tasks, \liveil, with optional RL, reaches 88 to 100\% success on seven tasks in 17 to 40 minutes from robot power-on, and 63 to 69\% on the two hardest tasks within an hour, in most cases before prior methods have begun learning online.

Much of the algorithmic machinery in existing robot learning methods is motivated by the need to learn efficiently from limited real-world data. Our work shows that making more effective use of human interventions can reduce the need for this machinery without sacrificing sample efficiency, enabling simpler and more efficient robot learning algorithms.

\section{Acknowledgments}

We thank Sungjae Park, Jason Lee, Sean Wu, Suzannah Wistreich, Satvik Sharma, Sarthak Kamat, Ria Doshi, Arushi Gupta, and Marcel Torne for helpful discussions on tasks and framing, Fran\c{c}ois Costa for discussions on kernels and systems, Pyrros Nikias Koussios for discussions on vision-based RL, and Jubayer Ibn Hamid for user testing and advice on framing. This work was supported by ONR grant N00014-22-1-2621. Our initial exploration used TPUs provided by the TPU Research Cloud and the TPU Builders Research Program.

\bibliographystyle{plainnat}
{\setlength{\parfillskip}{0pt plus 1fil}\bibliography{refs}}

\clearpage
\appendix

{\noindent\Large\bfseries Appendix\par}
\vspace{.6em}
\startcontents[appendix]
\printcontents[appendix]{}{1}{\setcounter{tocdepth}{2}}
\clearpage

\section{Method details}
\label{app:method}

This appendix gives the implementation details needed to reproduce \liveil (Section~\ref{sec:recipe}). All values are the ones used on the robot, and Table~\ref{tab:hparams} lists them. The code is at \url{\codeurl}; file paths below refer to it.

\subsection{Robot, observations, and actions}
\label{app:robot}

The robot has two 7-DoF arms, each with six arm joints and one parallel gripper, so actions and joint positions are 14-dimensional. An action is an absolute joint-position target for the next control step, sent at 20\,Hz through a per-step safety filter. The policy observes three $128\times128$ RGB images, from one external camera and one camera on each wrist, together with the 14 joint positions. Joint positions and actions are normalized per dimension.

Our setup uses kinesthetic teaching, as in Flash ALOHA and SPAR~\citep{yao2026flashalohalearningfast,yao2026spar}, rather than a teleoperation interface~\citep{zhao2023aloha,park2025dart}: when the operator takes over, both arms switch to gravity compensation and the operator moves them by hand~\citep{argall2009survey}; grippers closed at takeover keep their grip. Operator steps have no commanded position, so the recorded action $a_t$ is the measured joint position at the next control step, which matches the absolute joint-position action space of the policy~\citep{zhao2023aloha}. As in HG-DAgger~\citep{kelly2019hgdagger}, the operator alone decides when to intervene. The pedal has three buttons (\texttt{hardware/pedals.py}): one to take over or hand back control, one to mark success, and one to end the episode as a failure. 

Executing action chunks open-loop for several steps is standard for imitation policies~\citep{zhao2023aloha,chi2023diffusion}, and the delay between observing and acting must be handled explicitly when inference runs asynchronously~\citep{black2025rtc}. To hide inference latency, the robot requests the next chunk one control step before the current chunk runs out, from the observation at that step. The first action of the returned chunk corresponds to the step that is already committed and is skipped, so the robot executes the next $E=4$ of the $H=5$ predicted actions and issues one request every 200\,ms. At inference, the learner draws 8 candidate chunks with DDIM~\citep{song2021ddim} sampling ($\eta=1$, which recovers ancestral DDPM sampling~\citep{ho2020ddpm}) over the $L=10$ noise levels, the robot executes the first candidate that passes an acceleration check, and consecutive chunks are joined with a cubic polynomial blend. The blend matters for the stability of both imitation and RL: without it, the boundaries between chunks in autonomous rollouts are not smooth, and the resulting jerks enter the training data.

\subsection{Imitation}
\label{app:bc}

The image encoder (\texttt{learner/networks.py}) is a pre-activation ResNet-34~\citep{he2016resnet,he2016identity}, trained from scratch, with stage sizes $(3,4,6,3)$, GroupNorm~\citep{wu2018groupnorm} in place of batch normalization, and a 512-dimensional output, applied to the channel-stacked camera images; GroupNorm keeps the encoder's behavior independent of batch composition, which matters when batches are split across GPUs and when inference runs at batch size one~\citep{chi2023diffusion}. The noise-prediction network $\epsilon_\theta$ takes the image features, the normalized joint positions, learned Fourier features~\citep{tancik2020fourier} of the noise level, and the noised chunk, and is an MLP with three residual blocks of width 512, LayerNorm~\citep{ba2016layernorm}, and swish activations~\citep{ramachandran2017swish}, following the IDQL denoiser~\citep{hansenestruch2023idql}. A width of 512 was necessary for the 70-dimensional bimanual chunk: at width 256, the high-noise part of the noise-prediction map was under-fit and sampling occasionally diverged. Training images receive per-camera color jitter, a standard image augmentation for visuomotor learning from small datasets~\citep{laskin2020rad,kostrikov2020drq}; the cameras use fixed exposure and white balance.

The imitation examples are the operator-controlled steps of successful episodes, $\mathcal{D}_{H}=\{(o_t,A^{h}_t,m_t):(\tau,y)\in\mathcal{D},\,y=1,\,h_t=1\}$, where the target chunk $A^{h}_t=(a_t,\dots,a_{t+H-1})$ is truncated at the end of the operator's control segment. The mask $m_t\in\{0,1\}^H$ marks its valid entries. In place of the likelihood in Equation~\eqref{eq:bc}, we minimize the DDPM denoising loss~\citep{ho2020ddpm,chi2023diffusion} with $L$ noise levels,
\begin{equation*}
\mathcal{L}_{\text{IL}}(\theta)=\mathbb{E}_{(o,A,m)\sim\mathcal{D}_{H},\,\ell\sim\mathcal{U}\{1,\dots,L\},\,\epsilon\sim\mathcal{N}(0,I)}\Big[\big\|\,m\odot\big(\epsilon-\epsilon_\theta(\sqrt{\bar\alpha_\ell}\,A+\sqrt{1-\bar\alpha_\ell}\,\epsilon,\,\ell,\,o)\big)\big\|_2^2\Big],
\end{equation*}
which is a reweighted variational bound on the negative log-likelihood~\citep{ho2020ddpm}. Here $\epsilon_\theta$ is the noise-prediction network and $\bar\alpha_\ell$ the noise schedule.

The noise schedule is the variance-preserving schedule~\citep{song2021sde} with $L=10$ levels, as in IDQL~\citep{hansenestruch2023idql}. Each gradient step uses a minibatch of 960 examples drawn uniformly from $\mathcal{D}_{H}$, split across two GPUs as two microbatches of 240 on each, with gradients accumulated across microbatches and GPUs before a single Adam~\citep{kingma2015adam} step with learning rate $3\times10^{-4}$, no warm-up, and no learning-rate decay. The learner runs updates in blocks of 5 gradient steps, between which it ingests newly committed episodes and checkpoints. Updated weights are available to the next policy query as soon as a block finishes.

\subsection{RL updates}
\label{app:rl}

Algorithm~\ref{alg:rl} expands the RL block of Algorithm~\ref{alg:liveil} for the two policy-improvement steps we study (\texttt{learner/idql.py} and \texttt{learner/residual.py}). Both use the same buffer $\mathcal{D}$ as imitation, the sparse success reward, an ensemble of $M=10$ critics with LayerNorm whose target takes the minimum over a random pair of target critics~\citep{chen2021redq,ball2023rlpd}, and Polyak-averaged target networks~\citep{lillicrap2016ddpg}. They differ in the unit of a transition, in how the deployed policy $\hat\pi$ is formed, and in whether imitation continues.

A transition spans $n$ control steps, and $A^{(n)}_t=(a_t,\dots,a_{t+n-1})$ denotes the actions executed over them by the policy or the operator. Each critic $Q_{\psi_i}$, $i=1,\dots,M$, minimizes the temporal-difference loss on transitions sampled uniformly from $\mathcal{D}$,
\begin{equation}
\begin{aligned}
\mathcal{L}_Q(\psi_i)&=\mathbb{E}_{(o_t,A^{(n)}_t,R_t,o_{t+n},d_{t+n})\sim\mathcal{D}}\Big[\big(Q_{\psi_i}(o_t,A^{(n)}_t)-z_t\big)^2\Big],\\
z_t&=R_t+\gamma^{n}(1-d_{t+n})\min_{j\in\mathcal{I}}Q_{\bar\psi_j}(o_{t+n},\hat A_{t+n}),\qquad \hat A_{t+n}\sim\hat\pi(\cdot\mid o_{t+n}),
\end{aligned}
\label{eq:td}
\end{equation}
where $z_t$ is the target, $R_t$ is the discounted reward over the transition with per-step discount factor $\gamma$, $d_{t+n}$ is the terminal indicator, $\hat A_{t+n}$ is the deployed policy's next $n$ actions at $o_{t+n}$, $Q_{\bar\psi_j}$ are the target critics with parameters $\bar\psi_j$, and $\mathcal{I}$ is a random pair of them~\citep{chen2021redq}. Success is the only terminal state, so $d_{t+n}=1$ exactly when the episode succeeds within the transition, and a failed episode is treated as truncated, with $d=0$.

Critic selection follows IDQL~\citep{hansenestruch2023idql}. The critics score a whole executed chunk, so each transition spans the $E$ steps of one policy decision ($n=E$ in Equation~\eqref{eq:td}), with the per-step discount $\gamma=0.99$ compounded over them~\citep{li2025qchunking}. Operator segments are cut into windows of $E$ consecutive operator actions, which the critics score in the same way. Unlike imitation, which uses only the operator's steps of successful episodes, the critics train on every transition of both successful and failed episodes, and a failed episode bootstraps at its last step because it was ended by the operator rather than by the task. To deploy, the learner draws $K=16$ chunks from $\pi_\theta$ and ranks them by the minimum of a random pair of target critics,
\begin{equation}
\hat\pi(o_t)=\arg\max_{k\in\{1,\dots,K\}}\min_{j\in\mathcal{I}}Q_{\bar\psi_j}\big(o_t,A^{k}_{[E]}\big),\qquad A^1,\dots,A^K\sim\pi_\theta(\cdot\mid o_t),
\label{eq:select}
\end{equation}

where $A^{k}_{[E]}$ denotes the $E$ actions of the predicted chunk $A^k$ that the robot executes, and the robot executes the highest-ranked chunk that also passes its acceleration check. The TD target uses the same best-of-$K$ selection at the next observation, computed with a copy of $\pi_\theta$ held fixed within each learner block. Each learner block interleaves the usual imitation updates with 20 critic updates on minibatches of 64 transitions, as in EXPO and EXPO-FT~\citep{dong2026expo,dong2026expoft}.

Residual RL is described in Section~\ref{sec:recipe} and in Appendix~\ref{app:resid}. Its critics score single control steps ($n=1$), and its TD target uses the residual actor with clipped target-policy smoothing noise, as in TD3~\citep{fujimoto2018td3}.

\begin{figure}[!htbp]
\begin{recipebox}{RL updates within {\setlength{\fboxsep}{1.5pt}\colorbox{tablebest}{\liveil}}\label{alg:rl}}
\begin{algorithmic}
\normalsize
\LComment{(a) \textsc{Selection}, alongside imitation}
\State Initialize critics $Q_{\psi_{1:M}}$ and target critics $Q_{\bar\psi_{1:M}}\gets Q_{\psi_{1:M}}$
\LComment{Robot, at each policy query}
\State Execute the best of $K$ chunks sampled from $\pi_\theta$ (Eq.~\ref{eq:select})
\LComment{Learner}
\Loop
  \State Train $\pi_\theta$ by minimizing $\mathcal{L}_{\text{IL}}$ (Eq.~\ref{eq:bc})
  \State Train the critics by minimizing $\mathcal{L}_Q$ ($n=E$, Eq.~\ref{eq:td}), selecting $\hat A_{t+E}$ by Eq.~\ref{eq:select}
  \State Update the target critics by Polyak averaging
\EndLoop
\vspace{3pt}
\LComment{(b) \textsc{Residual}, after freezing}
\State Freeze $\bar\pi\gets\pi_\theta$, and initialize $\mu_\phi$ with a zero last layer, the critics, and their targets
\LComment{Robot, at each policy step}
\State Execute $b_t+\sigma\odot\operatorname{clip}\big(\mu_\phi(o_t,b_t)+\varepsilon,-1,1\big)$, with exploration noise $\varepsilon\sim\mathcal{N}(0,s_{\text{expl}}^2I)$
\LComment{Learner, after a few warm-up episodes}
\Loop
  \State Draw clipped noise $\xi\sim\operatorname{clip}\big(\mathcal{N}(0,s^2I),\pm c\big)$
  \State Smooth the target action, $\tilde a_{t+1}\gets b_{t+1}+\sigma\odot\operatorname{clip}\big(\mu_\phi(o_{t+1},b_{t+1})+\xi,-1,1\big)$
  \State Train the critics by minimizing $\mathcal{L}_Q$ ($n=1$, Eq.~\ref{eq:td}) with target action $\tilde a_{t+1}$
  \State Every second iteration, train $\mu_\phi$ by minimizing $\mathcal{L}_\mu$ (Eq.~\ref{eq:actor}) and publish $\phi$
  \State Update the target critics by Polyak averaging
\EndLoop
\end{algorithmic}
\end{recipebox}
\end{figure}

\subsection{Residual RL}
\label{app:resid}

After the freeze, the robot executes the frozen policy's action $b_t$ plus a bounded residual,
\begin{equation}
\hat a_t=b_t+\sigma\odot\mu_\phi(o_t,b_t),
\label{eq:residual}
\end{equation}
where $\mu_\phi$ has a $\tanh$ output in $[-1,1]$ and $\sigma$ is the per-joint bound given below. The residual actor and the critics share an input representation of the observation, in the style of residual policy learning~\citep{silver2018residual,johannink2019residual,ankile2025resip}: the 512-dimensional output of the critic's image encoder (the same architecture as the policy encoder, randomly initialized at the freeze, on the two wrist cameras only), the normalized joint positions, the most recently commanded action, and a one-hot encoding of the step's position within its chunk ($0,\dots,E-1$). The actor additionally receives the base action $b_t$, and each critic receives the action $a_t$. As with chunks, the residual for step $t+1$ is computed from the observation at step $t$, so that it is ready when step $t+1$ begins; the stored transitions follow the same convention.

In normalized units, $\sigma_j=\min(0.1,\;0.05\,\text{rad}/\text{std}_j)$ for each arm joint $j$, where $\text{std}_j$ is that joint's action standard deviation, and $\sigma_j=0$ for both grippers. The correction to each arm joint is therefore at most $0.1$ standard deviations and at most $0.05$\,rad. On threading a needle, this bounds the per-joint corrections to between $0.0002$ and $0.039$\,rad. The executed action then passes through the same per-step safety filter as every other command, and the robot falls back to the base action if the residual arrives late or is not finite.

The actor is an MLP with three hidden layers of 256 units and a zero-initialized output layer, so that training starts from the frozen policy rather than from a random perturbation of it~\citep{silver2018residual}. Each of the $M=10$ critics is an MLP with three hidden layers of 256 units and LayerNorm. The critic encoder is trained only through the critic loss; the actor and the TD target read its features with a stop-gradient, as in SAC-AE and DrQ~\citep{yarats2021sacae,kostrikov2020drq}, which prevents the actor's objective from shaping the representation. LayerNorm in the critics, together with the random-subset minimum of REDQ~\citep{chen2021redq}, stabilizes value learning at high update-to-data ratios~\citep{ball2023rlpd,hiraoka2022droq}. The actor loss is $\mathcal{L}_{\mu}(\phi)=-\mathbb{E}_{(o,b)\sim\mathcal{D}}\big[\frac{1}{M}\sum_{i}Q_{\psi_i}(o,\,b+\sigma\odot\mu_\phi(o,b))\big]+\lambda\mathcal{L}_{\text{sat}}(\phi)$, where the saturation penalty is $\mathcal{L}_{\text{sat}}=\mathbb{E}\big[\operatorname{relu}(|u|-1.5)^2\big]$ on the pre-$\tanh$ output $u$, with $\lambda=0.01$. Without it, the $\tanh$ output can saturate at $\pm1$, where its gradient vanishes and the actor locks into an arbitrary correction; this is a variant of the bound penalties used for $\tanh$ and squashed Gaussian policies~\citep{haarnoja2018sac}. Target critics are updated by Polyak averaging~\citep{lillicrap2016ddpg} with rate 0.005, the actor is updated after every second critic update, and target-policy smoothing noise regularizes the TD target, all as in TD3~\citep{fujimoto2018td3}. We clip the global gradient norm~\citep{pascanu2013difficulty} at 10, separately for the critics with their encoder and for the actor. The learner runs blocks of 20 critic updates on minibatches of 64 transitions, with an actor update after every second critic update, and periodically publishes the actor and the critic encoder to the robot. The number of critic updates never exceeds 20 times the number of steps collected after the freeze, the update-to-data ratio of REDQ and RLPD~\citep{chen2021redq,ball2023rlpd,doro2023replayratio}; on threading a needle, the achieved ratio was about 5.6.

Each recorded step $t$ whose successor $t+1$ (and $t+2$, unless $t+1$ is the successful last step) lies in the same control segment gives one transition. After the freeze, the robot records $b_t$ with every policy step. Steps recorded before the freeze have no residual, so their base action is the executed action. For operator steps, the learner computes the base actions by sampling one chunk from the frozen policy at every $E$-th step of the operator segment and assigning its executed entries to the next $E$ steps. These base actions are computed once per episode and cached, at the freeze for episodes collected before it and on arrival for later ones, so every minibatch reuses the same bases. If a control step takes longer than its 50\,ms budget, its transition is discounted by $\gamma$ raised to the number of elapsed steps, a semi-Markov treatment of variable-duration steps~\citep{sutton1999options,muppidi2026finding}.

After the freeze, the robot runs the frozen policy (with zero residual) for 4 committed episodes, and the residual then starts training. Exploration noise is added to the actor's output during collection and is turned off during evaluation.

\begin{table}[!htbp]
\centering\small
\caption{Hyperparameters of \liveil.}
\label{tab:hparams}
\begin{tabular}{llr}
\toprule
& Hyperparameter & Value \\
\midrule
\multicolumn{3}{l}{\textit{Control}}\\
& Control rate & 20\,Hz \\
& Chunk length $H$ / executed actions $E$ & 5 / 4 \\
& Image resolution / cameras & $128\times128$ / 3 \\
& Inference candidates / sampler & 8 / DDIM, $\eta=1$ \\
\midrule
\multicolumn{3}{l}{\textit{Imitation}}\\
& Noise levels $L$ & 10 \\
& Image encoder & ResNet $(3,4,6,3)$, 512-d \\
& Denoiser & 3 residual blocks, width 512 \\
& Batch size & 960 (2 GPUs) \\
& Optimizer / learning rate & Adam / $3\times10^{-4}$ \\
& Gradient steps per block & 5 \\
\midrule
\multicolumn{3}{l}{\textit{Residual RL}}\\
& Residual scale $\sigma$ & $\min(0.1, 0.05\,\text{rad}/\text{std})$; 0 for grippers \\
& Critics $M$ / target minimum over & 10 / random 2 \\
& Actor / critic MLP & $3\times256$ / $3\times256$, LayerNorm \\
& Discount $\gamma$ (per control step) & 0.99 \\
& Target update rate & 0.005 \\
& Exploration noise std & 0.2 \\
& Target smoothing noise $s$ / clip $c$ & 0.2 / 0.5 \\
& Batch size & 64 \\
& Critic updates per block & 20 \\
& Critic updates per actor update & 2 \\
& Update-to-data ratio cap & 20 \\
& Saturation penalty $\lambda$ / threshold & 0.01 / 1.5 \\
& Gradient-norm clip & 10 \\
& Learning rate (actor, critic, encoder) & $3\times10^{-4}$ \\
& Warm-up episodes after the freeze & 4 \\
\bottomrule
\end{tabular}
\end{table}

\section{System and kernel engineering}
\label{app:engineering}

\Liveil runs its learner on two NVIDIA A40 GPUs next to the robot, and these two GPUs have to do two things at once. They must train the policy as quickly as possible, and they must serve the robot's policy queries, one every 200\,ms, with low and predictable latency, because a late chunk stalls the robot and stale weights waste interventions (Section~\ref{sec:speed}). Asynchronous actor--learner architectures are standard in deep RL~\citep{mnih2016a3c,horgan2018apex,espeholt2018impala} and on real robots~\citep{gu2017deep,kalashnikov2018qtopt,luo2024serl,luo2024hilserl}, but they usually give inference its own hardware, or tolerate actor weights that are seconds to minutes old. In our setting the two goals conflict directly. With stock JAX~\citep{bradbury2018jax} and XLA, a request that arrives while an imitation step is running on the same GPU waits behind it, and making that step faster with larger fused kernels only makes the wait longer. This appendix describes how we resolve the conflict. The stock learner is \texttt{learner/live\_imitation\_stock.py}; \texttt{learner/live\_imitation.py} is the same algorithm with its hot paths on the custom kernels in \texttt{learner/fast/}, and \texttt{docs/KERNELS.md} describes how to port them to other hardware. None of the optimizations changes the model, the data, the loss, or the optimizer; they change only how the same computation is executed.

\subsection{Where the time goes}

We first profiled the unmodified JAX learner, which uses cuDNN~\citep{chetlur2014cudnn} for convolutions, on one A40. The image encoder dominates training time. An imitation microbatch of 240 examples takes 82\,ms for its forward and backward passes, of which 81\,ms is spent in the ResNet encoder~\citep{he2016resnet} and less than 1\,ms in the denoiser. At roughly 1.8\,TFLOP per microbatch, the encoder sustains about 23\,TFLOPS, well below the A40's 150\,TFLOPS peak for fp16 tensor-core arithmetic~\citep{nvidia2020ampere}. In roofline terms~\citep{williams2009roofline}, the convolutions themselves are compute-bound but run on TF32 rather than fp16 tensor cores, and the GroupNorm~\citep{wu2018groupnorm}, activation, and residual operations between them are memory-bound, writing every intermediate activation to DRAM and reading it back.

Inference has the opposite profile: it is dominated by overhead rather than arithmetic. Serving one request means encoding a single observation, running 10 denoising steps for 8 candidate chunks, and filtering and smoothing the result. On an idle GPU this takes 4.2\,ms, spread over more than 150 kernel launches: 36 small convolutions, about 70 fused normalization and activation kernels, and 10 denoiser passes. At batch size one, no single layer has enough work to occupy the GPU, so the time is spent mostly in launching kernels and synchronizing between them. The denoiser is limited by memory bandwidth instead, because each of its passes streams all 28\,MB of its fp32 weights from DRAM to process only 8 rows of input. On the robot, server-side inference took 13 to 14\,ms because requests also queued behind training work and incurred host-to-device copies and Python overhead.

\subsection{Faster imitation training with a custom encoder runtime}

We run the encoder's forward and backward passes on a custom CUDA runtime (\path{learner/fast/csrc/bc.cu} and \path{bc_conv.cu}), while the denoiser, the loss, and the Adam~\citep{kingma2015adam} update remain JAX code. The runtime is specialized to exactly one network, the $(3,4,6,3)$ ResNet with GroupNorm, one input shape of three $128\times128$ RGB cameras, and one GPU architecture (sm\_86), trading generality for speed in the spirit of hardware-specialized kernels such as FlashAttention~\citep{dao2022flashattention}.

Every convolution, together with its input-gradient and weight-gradient computations, is implemented as an implicit-GEMM kernel~\citep{chetlur2014cudnn} instantiated from CUTLASS~\citep{thakkar2023cutlass}, with fp16 operands and fp32 accumulation on the tensor cores. The intuition is that the encoder is a fixed sequence of matrix multiplications of known shapes, so the tile sizes and pipeline depths of each layer can be autotuned once for this GPU, in the manner of autotuning compilers such as TVM~\citep{chen2018tvm} and Triton~\citep{tillet2019triton}, and fp16 tensor cores perform these multiplications at twice the TF32 rate. To remove the memory-bound kernels between convolutions, we fuse GroupNorm, ReLU, the residual additions, max-pooling, color jitter, and image normalization into the convolutions' input staging and output epilogues. GroupNorm statistics are accumulated in the epilogue of the convolution that produces a tensor, and the normalization itself is applied while the next convolution loads that tensor, so normalized activations are never written to memory. Images are transferred to the GPU as \texttt{uint8} and normalized inside the first kernel, which reduces host-to-device traffic by a factor of four.

We follow standard mixed-precision practice~\citep{micikevicius2018mixed}. GroupNorm statistics, weight gradients, and master weights stay in fp32, and activation gradients are multiplied by a static loss scale of 1024 to avoid fp16 underflow. We validated the runtime against JAX on trained weights and real data. Per layer group, encoder gradients agree with JAX's default path to a cosine similarity of at least 0.9995, with a relative error of 0.02 to 0.03, comparable to the 0.014 to 0.02 difference between JAX's TF32 and fp32 modes. Over 300 updates from the same initialization and batches, the training loss of the custom runtime stays closer to the JAX loss than two JAX runs with identical inputs stay to each other, since GPU training is not bitwise deterministic.

The encoder is exposed to JAX as an XLA custom call (\texttt{learner/fast/bc.py}). Its backward pass reads the flax~\citep{heek2023flax} parameter leaves directly. It adds the parameter gradients into the running sum over microbatches in place, through aliased input and output buffers, rather than materializing per-microbatch gradients and summing them in about a hundred separate kernels. Each update splits the 960-example batch between the two GPUs (\texttt{Algorithm.step} in \texttt{learner/live\_imitation.py}). Rather than applying the update on one GPU and copying the parameters to the other, as in a parameter server~\citep{dean2012large}, the two GPUs exchange their gradient sums and both apply the identical elementwise Adam update, so the second GPU's update happens off the critical path; this is the replicated-optimizer form of data-parallel training~\citep{sergeev2018horovod,li2020pytorchddp}. A bitwise checksum every 25 steps re-synchronizes the two copies if floating-point differences ever make them diverge. Finally, drawing a batch with the original Python sampler held the interpreter lock for about 130\,ms per batch, which also delayed the handling of robot requests in the same process. A replacement sampler (\texttt{bc.gather}) draws the same rows in the same order, with the same random-number calls, but gathers the images in native threads with the lock released, and takes 23\,ms.

Together, these changes reduce the encoder's forward and backward pass on a 240-example microbatch from 81\,ms to 27\,ms, and a full microbatch including the denoiser from 94\,ms to 34\,ms. The learner's imitation throughput on the two GPUs rises from about 2{,}960 to between 7{,}600 and 8{,}200 examples per second, about $2.7\times$.

\subsection{Low-latency inference while training}

Robot inference runs as a single persistent CUDA kernel~\citep{gupta2012persistent} (\texttt{learner/fast/csrc/infer.cu}, driven by \texttt{learner/fast/infer.py}) that executes the entire request in one launch, covering image normalization, the full encoder, all 10 DDIM~\citep{song2021ddim} steps for the 8 candidate chunks, and the chunk window, smoothing, and bounds. The kernel places one thread block on each of the A40's 84 streaming multiprocessors and advances from layer to layer with software grid barriers, so control never returns to the host in the middle of a request. This addresses the launch-bound profile described above in the same way as persistent recurrent kernels~\citep{diamos2016persistentrnn} and fused small-batch inference engines: each layer's work is small, but the fixed cost of launching and synchronizing more than 150 kernels is removed. The convolutions use the same fused GroupNorm design as the training runtime, with the $1\times1$ projection of each downsampling block folded into the following $3\times3$ convolution as additional reduction dimensions.

The denoiser's bandwidth limit is addressed separately. Its weights are stored in fp16, which halves the bytes read per step, and they are pre-arranged in the exact fragment order that the tensor-core matrix instructions consume, so no shuffling is needed after loading. Loads use asynchronous copies and cache-policy hints that keep data reused across denoising steps resident in the 6\,MB L2 cache, while once-used data is streamed past it. As with the training runtime, the kernel's tile configuration is autotuned for this GPU.

Two scheduling mechanisms keep requests from waiting for training. First, the kernel runs on its own CUDA stream at the highest priority, so the GPU's scheduler runs it ahead of training work that has already been queued on XLA's stream. Second, because the request schedule is known in advance (one request every four control steps at 20\,Hz), the learner pauses its host-side dispatch of training work shortly before each expected request, so that the request also does not compete with training for the host. Each new policy snapshot is packed into the kernel's weight layout on the GPU by a precomputed gather and installed in stream order (\texttt{Infer.install}), in about 2.4\,ms, from a background thread, so the next request after an update uses the new weights.

The kernel reproduces the JAX policy's actions to within $4\times10^{-4}$\,rad, using the same random-number stream. A request takes 1.7\,ms of wall time on an idle GPU, against 4.4\,ms in JAX, and 1.1\,ms of GPU time while training runs at full throughput on the same GPU. Measured end to end with paced requests while imitation trains, the median request round trip falls from 18.4\,ms to 11.8\,ms, the fraction of requests that take more than 25\,ms falls from 1.9\% to between 0.7\% and 1.5\%, and imitation throughput rises from about 2{,}300 to between 6{,}800 and 7{,}700 examples per second. Together, these optimizations give the median policy lag of 115\,ms reported in Section~\ref{sec:recipe}.

\subsection{GPU layout for residual RL}

Before the freeze, both GPUs train the policy, and the first also serves inference. After the freeze (\texttt{learner/residual.py}), imitation stops, so the second GPU trains the critics and the residual actor alone, and the first serves both the frozen policy's chunks and the per-step residual. This allocation is why deferring value learning until the freeze is faster in wall-clock time than training a critic alongside imitation, as EXPO-FT does~\citep{dong2026expoft} (Section~\ref{sec:buffer}).

The critic's image encoder runs on the same custom runtime, but with fp32 activations, because fp16 activations overflowed when we trained the critic encoder in simulation: the encoder's GroupNorm makes its convolution weights scale-invariant, and Adam lets their norm grow steadily during training~\citep{arora2019theoretical,lyle2023plasticity}. The fp32 encoder's features agree with JAX to a relative error of $3.5\times10^{-3}$, and in a standalone benchmark it trains at 47 critic updates per second at batch size 64, against 26 with the JAX encoder. Frames and transitions are kept in device-resident tables that grow in fixed-size chunks, and minibatches are gathered on the device by a separate small compiled function, so that appending episodes never triggers a recompilation of the update and minibatches are never copied from the host.

The robot requests a residual at every 50\,ms control step. Computing it takes 4.8\,ms at the median and 9.1\,ms at the 99th percentile on the first GPU while the second trains, and the full round trip from the robot takes 10\,ms at the median, with 0.6\% of steps exceeding the 45\,ms budget. A late or non-finite residual sets that step's correction to zero rather than delaying the robot, so the robot falls back to the frozen policy, which is the safe default of residual policies~\citep{silver2018residual,johannink2019residual}. Updates whose loss or gradients are not finite are skipped rather than applied, snapshots of the residual are retained so that the operator can roll back to an earlier one. The learner's complete state, including replay contents, optimizer states, and random-number generator states, is checkpointed so that an interrupted run resumes exactly where it stopped.

\section{Final success and wall-clock time of every variant}
\label{app:results}

Table~\ref{tab:results} reports the final success of every method and variant on the four comparison tasks, with wall-clock time from robot power-on. Figure~\ref{fig:results} shows the corresponding curves.

\begin{table}[!htbp]
\centering\small
\caption{\textbf{The best variant of \liveil achieves higher final success in less wall-clock time.} Each online human-in-the-loop method receives the same online learning time on a given task. Success is reported in rounded percentages and time is in minutes from power-on. Best reported results are highlighted.}
\label{tab:results}
\setlength{\tabcolsep}{4pt}
\begin{tabular}{@{}lrrrrrrrr@{}}
\toprule
& \multicolumn{2}{c}{Cut paper} & \multicolumn{2}{c}{Pour wine} & \multicolumn{2}{c}{Take a photo} & \multicolumn{2}{c}{Strike a match} \\
\cmidrule(lr){2-3}\cmidrule(lr){4-5}\cmidrule(lr){6-7}\cmidrule(lr){8-9}
Method & \% & min & \% & min & \% & min & \% & min \\
\midrule
\Liveil & \cellcolor{tablebest}\textbf{100} & 20 & \cellcolor{tablebest}\textbf{100} & 22 & 63 & 50 & 75 & 17 \\
\Liveil + residual RL & 88 & 20 & -- & -- & -- & -- & \cellcolor{tablebest}\textbf{88} & 17 \\
\Liveil + IDQL & 94 & 20 & 94 & 22 & \cellcolor{tablebest}\textbf{69} & 50 & 81 & 17 \\
Online HG-DAgger & 88 & 80 & 75 & 92 & 50 & 143 & 75 & 83 \\
EXPO-FT & 69 & 100 & 31 & 112 & 25 & 163 & 75 & 103 \\
HIL-SERL & 0 & 55 & 0 & 67 & 0 & 118 & 0 & 58 \\
\bottomrule
\end{tabular}
\end{table}

\section{Data dilution after offline training}
\label{app:dilution}

\begin{figure}[!htbp]
  \centering
  \includegraphics[width=\linewidth]{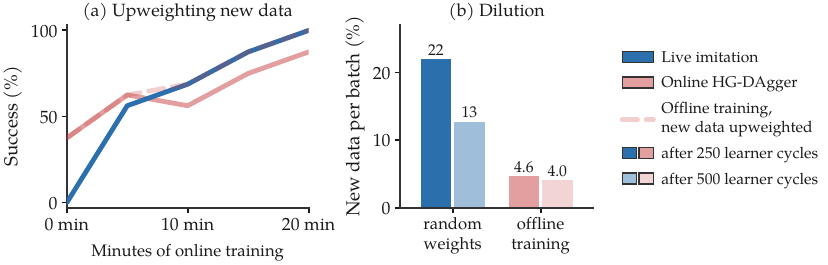}
  \caption{Data dilution after offline training, on cutting paper. (a) Success against online minutes from random weights, after offline training on 30 demonstrations, and after offline training with new interventions upweighted to 22\% of each batch (dashed). (b) Share of each training batch that is new intervention data, from random weights (blue) and after offline training (red), after 250 (dark) and 500 (light) learner cycles.}
  \label{fig:dilution}
\end{figure}

After offline training, the 30 demonstrations dominate the replay buffer, and new interventions make up 4.6\% of each training batch, against 22\% when training from random weights (Figure~\ref{fig:dilution}b). When new interventions are instead sampled at 22\%, the offline-trained policy reaches the same final performance as the policy from random weights (Figure~\ref{fig:dilution}a, dashed).

\section{How fast online human data must reach the policy}
\label{app:imitationspeed}

\begin{figure}[!htbp]
  \centering
  \includegraphics[width=\linewidth]{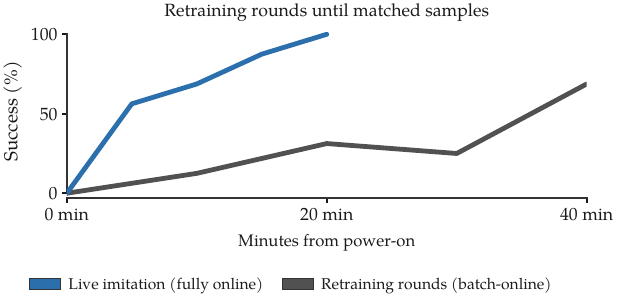}
  \caption{Retraining rounds on cutting paper against minutes from power-on. The same imitation learner from random weights, with the same operator protocol, run fully online (\liveil) or batch-online in retraining rounds (4 minutes of collection with a fixed policy, then 4 minutes of retraining with the robot idle), until the rounds have collected as many samples as \liveil did in 20 minutes.}
  \label{fig:speed}
\end{figure}

The retraining rounds in Section~\ref{sec:offline} keep the policy fixed while the robot collects for 4 minutes, then retrain it for 4 minutes, and the robot is idle for half of their time. On cutting paper, we continue them until they have collected as many samples as \liveil did in 20 minutes, which takes 5 rounds and 40 minutes (Figure~\ref{fig:speed}). With that data they reach 69\%, above offline imitation matched in total samples and below \liveil (Figure~\ref{fig:why}). Learning fully online therefore helps in two ways. At matched total samples, it reaches higher success, since later interventions correct a policy that has already trained on earlier ones. It also trains while the robot collects, with no robot time spent waiting for training.

\section{Training the residual on a frozen policy}
\label{app:fork}

On threading a needle, we fork one \liveil run at minute 30 into three variants: a residual on the frozen policy, the same residual and critic while imitation keeps training, and EXPO-FT with \liveil. Fast critic learning depends on many critic updates per transition~\citep{chen2021redq,hiraoka2022droq,doro2023replayratio,ball2023rlpd}, and on fixed hardware the critic's updates per second matter as much.

\begin{figure}[!htbp]
  \centering
  \includegraphics[width=\linewidth]{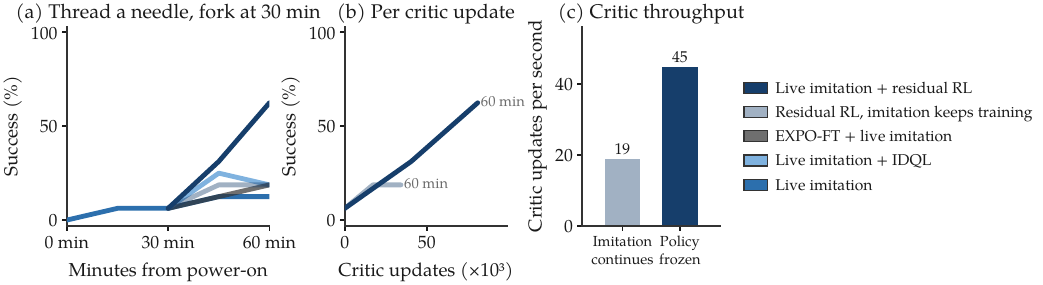}
  \caption{Training the residual on a frozen or a still-training policy. (a) One \liveil run on threading a needle, forked at minute 30 into variants that share every setting except what follows the fork, with IDQL and \liveil alone from Figure~\ref{fig:improvement} for reference. No variant has an offline phase, so minutes count from power-on. (b) The two residual variants against critic updates after the fork. Both end at minute 60, and the variant whose imitation keeps training reaches fewer updates in that time. (c) Critic updates per second on the critic's GPU, with imitation still training and with the policy frozen.}
  \label{fig:fork}
\end{figure}

\question{Freezing the policy gives the critic more updates per minute.} At 60 minutes, the residual on the frozen policy reaches 63\%. The same residual and critic reach 19\% while imitation keeps training, and EXPO-FT with \liveil, which trains its critic and edit policy alongside imitation, reaches 19\% (Figure~\ref{fig:fork}a). Plotted against critic updates instead of minutes, the two residuals follow about the same curve (Figure~\ref{fig:fork}b). The difference in minutes therefore comes from how many critic updates each variant gets. Each imitation update is split across both GPUs. While imitation trains, the critic's GPU also runs half of every imitation update, and the critic manages 19 updates per second (Figure~\ref{fig:fork}c). Once the policy is frozen, that GPU runs only the critic, at 45 updates per second during the run.

\end{document}